%% file: main.tex
\RequirePackage{fix-cm}
\documentclass[11pt,twocolumn,letterpaper]{article}
\usepackage[letterpaper,textwidth=6.875in,textheight=8.875in,top=0.9in,centering,footskip=26pt]{geometry}
\usepackage{amsmath,amssymb}
\usepackage[T1]{fontenc}
\usepackage{times,microtype}
\usepackage{graphicx,booktabs,tabularx,array,xcolor,cite}
\usepackage{titlesec,caption,tikz,placeins}
\usetikzlibrary{arrows.meta,calc,positioning}
\definecolor{Ink}{HTML}{142D41}
\definecolor{Accent}{HTML}{006E67}
\definecolor{Slate}{HTML}{41596D}
\definecolor{Fine}{HTML}{CBD8DE}
\definecolor{Language}{HTML}{614885}
\definecolor{Train}{HTML}{96500F}
\definecolor{Cmodel}{HTML}{285491}
\usepackage[unicode,bookmarksnumbered,colorlinks,linkcolor=Cmodel,citecolor=Cmodel,urlcolor=Cmodel]{hyperref}
\hypersetup{pdftitle={JEPA Dots 2: Toward General Physical Intelligence - Grounding Robot Actions with Cross-View Object and Goal Queries},pdfkeywords={JEPA Dots 2, JEPA-Dots, dynamics-oriented task separation, action-conditioned prediction, robot manipulation, LIBERO, latent representations, action selection, content-structure decomposition}}
\input{authors}
\titleformat{\section}{\bfseries\large}{\thesection.}{0.42em}{}
\titleformat{\subsection}{\bfseries\fontsize{11.4}{13.4}\selectfont}{\thesubsection.}{0.42em}{}
\titlespacing*{\section}{0pt}{9pt plus 2pt minus 1pt}{4pt}
\titlespacing*{\subsection}{0pt}{7pt plus 1pt minus 1pt}{3pt}
\DeclareCaptionFont{pcap}{\fontsize{9}{10.8}\selectfont}
\begin{document}
\twocolumn[{\centering
\vspace*{2pt}
{\fontsize{16.3}{19.3}\selectfont\bfseries JEPA Dots 2: Toward General Physical Intelligence\par}
\vspace{5pt}
{\fontsize{12.4}{15}\selectfont\itshape Grounding Robot Actions with Cross-View Object and Goal Queries\par}
\vspace{7pt}
{\def\reviewplaceholder{\normalsize Review and position paper \enspace $\cdot$ \enspace December 20, 2026}\ifx\authorline\reviewplaceholder\normalsize December 20, 2026\else\authorline\fi\par}
\vspace{13pt}}]
\correspondingauthornote

\setlength{\abovedisplayskip}{5pt plus 1pt minus 1pt}
\setlength{\belowdisplayskip}{5pt plus 1pt minus 1pt}
\setlength{\abovedisplayshortskip}{2pt}
\setlength{\belowdisplayshortskip}{3pt}

\begin{abstract}
A joint-embedding predictive architecture (JEPA) can accurately predict visual features that omit the physical information a robot needs to choose an action. Building on JEPA Dots, a dual-latent world model that separates physical dynamics from task intentions, we introduce JEPA Dots 2, which grounds language-guided robot actions through cross-view object and goal queries. We regularize visual features in subspaces to avoid collapse. The predictor uses only the observation history and motor commands. The policy also uses the instruction to guide two queries across camera views, one for the object to manipulate and one for its destination. In each of five LIBERO scenes, Dots~2 placed a bowl on the plate or the stove as instructed. On TR2, the dual-arm platform developed at Z Robotics, Dots~2 adapted its actions to changes in the scene. One policy redirected a block when the operator moved the target frame, and another regrasped a pen after it slipped.
\end{abstract}

\suppressfloats[t]
\begin{figure}[t]
\centering
\resizebox{\linewidth}{!}{%
\begin{tikzpicture}[x=1pt,y=1pt,line cap=round,line join=round,every node/.style={inner sep=0pt,text=DInk,font=\sffamily\fontsize{8.4}{9.3}\selectfont}]
\definecolor{DInk}{HTML}{18374A}
\definecolor{DPine}{HTML}{087E78}
\definecolor{DSlate}{HTML}{506978}
\definecolor{DWarm}{HTML}{BB6C29}
\definecolor{DViolet}{HTML}{73589A}
\definecolor{DGrid}{HTML}{9CB3BC}
\path[use as bounding box] (0,0) rectangle (249,143);
\tikzset{headline/.style={anchor=west,font=\sffamily\bfseries\fontsize{10.5}{11.5}\selectfont}}
\node[headline] at (1,135) {Observed world};
\node[text=DSlate] at (21,118) {Over shelf};
\node[text=DSlate] at (68,118) {Past edge};
\def\samplecube#1#2#3#4{\begin{scope}[shift={(#1,#2)}]
 \fill[#3!72] (-6,0) -- (0,-2.8) -- (0,4) -- (-6,6.8) -- cycle;
 \fill[#3] (0,-2.8) -- (6,0) -- (6,6.8) -- (0,4) -- cycle;
 \fill[#3!44] (-6,6.8) -- (0,9.6) -- (6,6.8) -- (0,4) -- cycle;
 \ifnum#4=1
  \foreach \t in {0,2.3,4.6}{\draw[white!88!#3,line width=.53pt] (.6,{\t-1.65}) -- (5.4,{\t+.58});}
 \else
  \foreach \x/\y in {1.5/-.8,3.4/1,4.9/2.7,1.5/2.6,3.4/4.4}{\fill[#3!42] (\x,\y) circle (.38pt);}
 \fi\end{scope}}
\def\worldtile#1#2#3#4#5{\begin{scope}[shift={(#1,#2)}]
 \fill[DGrid!11,rounded corners=2.5pt] (0,0) rectangle (41,34);
 \fill[DGrid!29] (2,10) -- (20,10) -- (25,13) -- (7,13) -- cycle;
 \fill[DSlate!58] (2,10) -- (20,10) -- (20,7.8) -- (2,7.8) -- cycle;
 \fill[DSlate!78] (20,10) -- (25,13) -- (25,10.8) -- (20,7.8) -- cycle;
 \samplecube{#5}{18}{#3}{#4}\end{scope}}
\worldtile{0}{75}{DWarm}{0}{12}\worldtile{47}{75}{DWarm}{0}{32}
\worldtile{0}{35}{DViolet}{1}{12}\worldtile{47}{35}{DViolet}{1}{32}
\draw[DGrid!75,line width=.55pt] (1,29) -- (87,29);
\node[anchor=west,text=DSlate,font=\sffamily\itshape\fontsize{8}{9}\selectfont] at (1,19) {Two surface finishes};
\fill[DViolet!13] (89,94) .. controls (102,94) and (99,86) .. (111,84) -- (111,80) .. controls (98,81) and (99,91) .. (89,91) -- cycle;
\fill[DPine!16] (89,50) .. controls (102,50) and (101,61) .. (111,64) -- (112,68) .. controls (96,63) and (100,54) .. (89,53) -- cycle;
\fill[DViolet!24] (146,81) .. controls (164,83) and (161,111) .. (178,111) -- (178,108) .. controls (163,107) and (166,78) .. (147,75) -- cycle;
\fill[DPine!27] (147,72) .. controls (165,70) and (164,46) .. (178,46) -- (178,42.7) .. controls (160,42.7) and (161,66) .. (146,66) -- cycle;
\begin{scope}[shift={(130,75)}]
 \fill[DPine!6] (0,0) ellipse (23pt and 25pt);
 \draw[DViolet!48,line width=1.15pt] (-23,2) .. controls (-23,21) and (-9,29) .. (8,23);
 \draw[DPine!65,line width=1.15pt] (23,-2) .. controls (23,-18) and (10,-28) .. (-8,-23);
 \fill[DViolet] (8,23) circle (1.5pt);\fill[DPine] (-8,-23) circle (1.5pt);
 \node[font=\sffamily\bfseries\fontsize{13}{14}\selectfont] at (0,3) {Dots 2};
 \node[text=DSlate,font=\sffamily\fontsize{7.3}{8.4}\selectfont] at (0,-9) {predict $\cdot$ act};
\end{scope}
\node[headline,text=DViolet] at (178,135) {Content latent};
\foreach \x/\col in {181/DWarm,212/DViolet}{\fill[\col!14,rounded corners=2pt] (\x,100) rectangle ++(24,21);\fill[\col!84,rounded corners=2pt] (\x,103) rectangle ++(22,20);}
\begin{scope}\clip[rounded corners=2pt] (181,103) rectangle ++(22,20);
 \foreach \a in {0,...,4}\foreach \b in {0,...,4}{\fill[DWarm!43] ({182+4.8*\a+1.7*mod(\b,2)},{105+4.4*\b}) circle (.77pt);}\end{scope}
\begin{scope}\clip[rounded corners=2pt] (212,103) rectangle ++(22,20);
 \foreach \a in {190,196,...,235}{\draw[white!79!DViolet,line width=1.3pt] (\a,103) -- ++(24,20);}\end{scope}
\node[anchor=west,text=DSlate] at (178,88) {Color and texture};
\draw[DGrid!55,line width=.45pt] (178,76) -- (248,76);
\node[headline,text=DPine] at (178,64) {Structure latent};
\foreach \sx in {179,216}{
  \fill[DGrid!38] (\sx,20) rectangle ++(20,2.4);
  \draw[DSlate,line width=.8pt] (\sx,22.4) -- ++(20,0) -- ++(0,-2.4);}
\draw[DInk,line width=1.45pt] (190,53) -- (190,49)
  (180,40) -- (180,44) -- (185,49) -- (195,49) -- (200,44) -- (200,40);
\fill[DPine,rounded corners=.7pt] (186.8,31.5) rectangle ++(6.4,6.4);
\draw[DPine,densely dotted,line width=.85pt] (190,29.8) -- (190,23.7);
\fill[DPine,rounded corners=.7pt] (238.5,36.5) rectangle ++(7,7);
\draw[DInk,line width=1.45pt] (242,53) -- (242,49)
  (237.7,37.8) -- (237.7,44) -- (239.4,49) -- (244.6,49) -- (246.3,44) -- (246.3,37.8);
\draw[DPine,line width=1.45pt] (234.5,40) -- (219,40);
\fill[DPine] (216.5,40) -- (222.2,43.5) -- (222.2,36.5) -- cycle;
\node[text=DSlate,font=\sffamily\fontsize{7.7}{8.5}\selectfont] at (190,8) {Release};
\node[text=DSlate,font=\sffamily\fontsize{7.7}{8.5}\selectfont] at (231,8) {Move back};
\end{tikzpicture}}
\par\vspace{3pt}
{\raggedright\fontsize{9}{11}\selectfont\emph{The idea behind the Content--Structure extension (Sec.~\ref{sec:action}).} Changing the surface finish leaves the release decision unchanged. Moving the block past the edge requires the robot to bring it back over the shelf before opening the gripper.\par}
\end{figure}

\section{Introduction}
A joint-embedding predictive architecture (JEPA) can avoid representation collapse and still discard the physical information a robot needs to choose an action. The encoder defines the latent space in which a JEPA predicts future observations~\cite{lecun2022,assran2023ijepa,bardes2024vjepa,assran2025vjepa2}. If the encoder maps two outcomes to the same vector, the loss cannot distinguish them. Regularizing the embedding distribution, as in LeWorldModel (LeWM)~\cite{maes2026lewm}, helps prevent collapse. Yet even a high-rank embedding can encode surface appearance in detail while omitting whether an object is supported.

Consider a robot holding a block above a shelf. Changing the color of the shelf may alter much of the image without affecting whether it is safe to release the block. A slight shift past the edge, however, means the robot must move the block back before releasing it. What matters for this decision is whether the shelf will support the block (Sec.~\ref{sec:position}).

At Z Robotics, we began this research in early 2024 with the hypothesis that understanding the physical world is fundamental to general intelligence. Our aim is to enable robots to transfer learned dynamics across unfamiliar real-world situations. For example, a robot should be able to apply what it has learned about support to a shelf it has never seen.

We propose three fundamental challenges in JEPA-native physical world models---representation collapse, action grounding, and predictive uncertainty calibration. We address the first two by regularizing visual features and training a policy to relate the observed physical state to the goal specified by the instruction. 

Driven by our belief that understanding the physical world is fundamental to general intelligence, we introduced JEPA Dots ~\cite{pan2026dots}, a world model that separates physical dynamics from task goals. In LIBERO experiments, changing the instruction in a fixed scene led Dots to select different actions without altering its predictions for a given action sequence.

JEPA Dots~2 uses the instruction to select visual evidence before spatial pooling (Fig.~\ref{fig:arch}). Consider moving a bowl onto a plate. The wrist camera may show the bowl most clearly, while the external camera shows the plate. We let an object query and a goal query weight the two views independently. In parallel, an instruction-independent branch encodes the physical history. To avoid subspace collapse, we regularize eight groups of visual features independently (Sec.~\ref{sec:subspace}).

The two representations give the action expert a compact view of the scene. In our two-camera LIBERO setup, the expert reuses four history tokens and three task tokens across all eight steps of action generation. The pretrained perception module processes the full image grids once per decision. We reuse the visual projector and Qwen weights from JEPA-WAM~\cite{lin2026jepawam} and train the 7.87M-parameter downstream network from scratch. Its shared prediction and control module accounts for 4.61M parameters (Sec.~\ref{sec:budget}).

In five matched LIBERO scenes, changing only the requested destination alters the first action sequence. Dots~2 places the bowl on the requested plate or stove in each scene (Sec.~\ref{sec:switch}). Across the 40 LIBERO tasks seen in training, the largest gains over Dots occur on long-horizon tasks (Table~\ref{tab:success}). On TR2, the instruction stays fixed during each trial. One policy redirects a block toward a displaced target. A second policy returns to a dropped pen and picks it up again (Sec.~\ref{sec:discussion}).

We also study what a predictor must retain to distinguish the consequences of two commands. In a separate Content--Structure extension of Dots~2 (Sec.~\ref{sec:action}), we replay the same arm motion with different gripper commands. Separating appearance from spatial placement improves color transfer across similar demonstrations. We find no corresponding gain in predicting differences between gripper outcomes or in closed-loop success.

\section{Related Work}

\paragraph{Anti-collapse objectives for predictive models.} LeJEPA uses random projections to encourage an isotropic Gaussian distribution of embeddings~\cite{balestriero2025lejepa}. LeWM combines this regularizer with next-step prediction and plans with the learned dynamics~\cite{maes2026lewm}. Sub-JEPA applies the Gaussian constraint within lower-dimensional subspaces, allowing dependencies between them~\cite{zhao2026sub}. Where the constraint acts also matters. SADL studies how an encoder can lose variation even when its projector retains it~\cite{sun2026sadl}.

The geometry of an embedding alone cannot establish its usefulness for control. Chen~\cite{chen2026global} constructs stationary processes for which every global optimum of a predictive objective discards a recoverable task variable. In manipulation, a representation can encode many aspects of appearance yet fail to distinguish two grasps that produce different object motions when the arm lifts.

\paragraph{Separating appearance from motion.} Video prediction offers a way to study this distinction. Villegas et al.~\cite{villegas2017motion} combine appearance with motion estimated from frame differences, while Denton and Birodkar~\cite{denton2017video} use temporal coherence to separate stable features from those that change within a clip. In robot video, Finn et al.~\cite{finn2016interaction} condition the motion of image pixels on the robot's command. For control, an additional consideration is which changes matter to the task. Task Informed Abstractions separates visual distractors from reward-relevant features~\cite{fu2021abstractions}, and Denoised MDPs also account for which factors the agent can control~\cite{wang2022denoised}.

DiLA~\cite{zhang2026dila} stores appearance in a separate memory and infers latent actions from changes in spatial structure. In our setting the robot commands are known. We can therefore replay two commands from the same state and check where the predictor places a given object's appearance in each case (Sec.~\ref{sec:action}).

\paragraph{From goals to actions.} INTACT learns to select actions from visual goals and local transitions without searching over candidate actions~\cite{intactFramework}. An independent reproduction, \emph{open\_solved\_jepa}~\cite{openSolvedAudit}, measures how language aligns with latent displacements using centered kernel alignment and displacement direction. We study the behavioral response to language by holding the scene fixed and measuring how a change in the requested destination affects the first action sequence and the eventual placement.

\paragraph{How policies use predictions.}\label{sec:policy}
Robot policies differ in how they use predictions at deployment. La-JEPA and JEPA-WAM train on future features and generate actions directly~\cite{clemente2026lajepa,lin2026jepawam}. JAM shares a temporal model between prediction and control~\cite{meng2026jam}. In V-JEPA Policy, the action expert reads contextual keys and values from the predictor~\cite{zhang2026policy}, while LeWAM can use latent rollouts to refine proposed actions~\cite{fu2026lewam}. Dots~2 trains on future features but selects actions directly from the observation history and the instruction. This design makes it important to distinguish what the policy can do from what its predictor can forecast.

\section{Method}

\subsection{From physical state to action choice}\label{sec:position}
We call a physical distinction relevant to a decision if it reverses the preference between two available actions for the same goal. In the shelf example, the alternatives are to release the block immediately or move it back before release.

Let $b$ denote a history of images and proprioceptive measurements. For a fixed goal $g$, consider two command sequences $a$ and $a'$ that are feasible in both situations. Let $V_g(b,a)$ be the expected utility of executing $a$ after history $b$ over a fixed horizon. For the shelf example, a suitable utility rewards successful placement and assigns a small cost to additional motion. The preference between the two commands depends on the sign of
\begin{equation}
 \Delta_g(b)=V_g(b,a)-V_g(b,a').
\end{equation}
Let $R(b,g)$ denote all information about the scene and goal available to the action expert. If the preferred command reverses between histories $b$ and $b'$, an expert that chooses optimally in both cases must be able to distinguish them. Thus
\begin{equation}
 \Delta_g(b)\Delta_g(b')<0\quad\Longrightarrow\quad
 R(b,g)\ne R(b',g).
 \label{eq:transfer}
\end{equation}
An expert given identical inputs must produce the same distribution over actions. Distinct inputs, however, do not guarantee that the expert uses the relevant difference. For example, a change in background color could also separate two embeddings. A behavioral test should therefore vary the position of the support independently of its appearance and check whether the policy switches actions when the preferred command changes.

\paragraph{Implications for Dots~2.} The position of the block matters relative to the support named by the instruction. The wrist camera may show the block clearly while the external camera reveals its position relative to the edge. Dots~2 gives the action expert access to a physical history $H(b)$ and task tokens $G(b,g)$, so that $R(b,g)=(H(b),G(b,g))$ (Fig.~\ref{fig:arch}). Separate queries for the object and destination let the expert draw on both views for each role. A distinction lost in the pooled history may still be available through the task tokens.

The predictor and the action expert share visual features but receive different supervision. The predictor forecasts visual features under the demonstrated commands. The expert imitates the demonstrator without estimating $\Delta_g$. A demonstration reveals only the outcome of the executed sequence. To assess whether the policy responds to a reversal in preference, we would need the outcomes of both commands at each of two histories.
\subsection{Compact dual-latent control architecture}\label{sec:case}
In the LIBERO setup, the robot receives an instruction, its proprioceptive state and two successive frames from each of the wrist and external cameras. The original Dots policy~\cite{pan2026dots} modulates each view's ResNet-18 features with a frozen MiniLM instruction embedding through residual FiLM. It pools each view into one task token before combining the views.

Dots~2 pools features by task role. An object query and a goal query each search both camera grids before pooling. Each contributes one vector to the action expert, regardless of how the attention is distributed across cameras (Fig.~\ref{fig:arch}b). The physical history is computed separately, without the instruction.

\input{sections/architecture}

\paragraph{Visual and language features.}
The perception module in Fig.~\ref{fig:arch}a uses a frozen V-JEPA 2.1 visual backbone~\cite{mur2026vjepa21}. From the \href{https://github.com/SpriteWithoutIce/JEPA_WAM}{JEPA-WAM Base VLM} checkpoint~\cite{lin2026jepawam}, we load only the visual projector and Qwen2.5-0.5B. We train the downstream modules in Fig.~\ref{fig:arch}b--c from scratch. We keep the projector and the original Qwen weights fixed and train rank-32 LoRA adapters on Qwen's query, key, value and output projections~\cite{qwen2024report,hu2021lora}.

We encode each image independently. A trainable adapter combines features from blocks 17 and 23 into a spatial grid that both branches can use. A second path provides visual context for interpreting the instruction. Block 23 supplies 576 patch features per current view. The frozen projector reduces their dimensionality from 1,024 to 896. Qwen reads the resulting 1,152 visual tokens before the instruction, so each word can be interpreted in the context of both views.

The task queries use the final hidden states at the instruction words. We retain the 64 trailing action placeholders used by JEPA-WAM~\cite{lin2026jepawam} for input compatibility. Qwen's causal mask prevents these later tokens from influencing the instruction states.

\paragraph{Computing the task tokens.}
We resize each $128\times128$ simulator image to $384\times384$ and concatenate the normalized features from ViT-L/16 blocks 17 and 23 (zero-based). The adapter projects the resulting 2,048 channels at each location to 256 dimensions, adds camera and position embeddings and applies two transformer layers within each image. This yields a $24\times24$ grid per view.

Two learned queries attend to the projected instruction states. The resulting vector $q_r$ for each role $r$ (object or destination) scores all $N=1{,}152$ locations $X_i$ in the two current views. A single softmax across both views lets each role draw on either camera. We add the projected visual readout $v_r^{\mathrm{out}}$ to the query and normalize the sum to obtain the role token $g_r$.
\begin{align}
 s_{ri}&=q_r^\top W_k X_i/\sqrt{256},\qquad
 \alpha_{ri}=\frac{\exp(s_{ri})}{\sum_j\exp(s_{rj})},\notag\\
 v_r^{\mathrm{out}}&=W_o\sum_i\alpha_{ri}v_i,\quad
 g_r=\operatorname{LN}(q_r+v_r^{\mathrm{out}}).
 \label{eq:lookup}
\end{align}
Each value $v_i$ combines the projected feature at site $i$ with its local mean over a $3\times3$ window in the same view. We average the projected hidden states over the instruction words to obtain $m$, excluding padding and prompt tokens. We project $g_{\mathrm{obj}}$, $g_{\mathrm{dst}}$ and $m$ to 192 dimensions each to form $G$. Equation~\eqref{eq:lookup} retains the query itself through a residual connection. The instruction can therefore change the expert's input through $q_r$ and $m$ even when the spatial weights $\alpha_{ri}$ barely change.

\paragraph{Region supervision.} We annotate 24 demonstrations across 12 tasks. At each labeled instant, we encourage the query to attend to its target by minimizing the negative logarithm of the attention mass inside the annotated region. For this loss we normalize over views verified by simulator replay and omit roles with no visible target. The policy itself always reads both views. Combining annotations across views gives 2,890 frame--role pairs at 1,445 instants. With replacement sampling, only 12,848 of 1,920,000 sampled roles (0.669\%) contribute to the region loss. The policy needs no masks at deployment.

\subsection{Countering subspace collapse in Dots~2}\label{sec:subspace}
Dots~2 learns the visual representation that serves as its own prediction target. For each image, a spatial softmax gives an expected location for each feature channel. A trainable projection maps these coordinates to $z\in\mathbb{R}^{192}$. We add an embedding of the 15-dimensional robot state to form a history token. Two frames from each camera give four tokens in $H$.

Given $H$ and two demonstrated commands, the predictor forecasts each camera's visual vector at $t+2$. Gradients from the squared prediction error update both the prediction and its target. Even with a frozen backbone, the projection could map every image to the same vector. A constant predictor would then have zero prediction error. In subspace collapse, some projections of $z$ become nearly constant while others still vary.

We counter this failure with subspace SIGReg~\cite{zhao2026sub}. Let $P_k$ project $z$ into the $k$th of eight fixed 24-dimensional subspaces. Each group $B$ contains visual vectors from the same camera and time step across the minibatch. Let $\mathcal{B}$ denote the set of groups with at least two valid examples. We minimize the average penalty
\begin{equation*}
\mathcal{L}_{\rm sub}=\frac{1}{8|\mathcal{B}|}\sum_{B\in\mathcal{B}}\sum_{k=1}^{8}
\operatorname{SIGReg}\!\left(\{P_k z:z\in B\}\right).
\end{equation*}
SIGReg encourages each projected distribution to approach a standard Gaussian. A constant projection incurs a penalty even if other subspaces vary. Grouping by camera and time prevents differences between views or frames from supplying this variation. Applying the penalty before adding proprioception prevents changes in robot pose from masking a constant visual signal.

A representation could satisfy this constraint by encoding surface appearance while losing the position of the shelf edge. Two additional losses guide feature selection for control. Region supervision directs the object and goal queries toward annotated regions, and the action loss rewards agreement with demonstrated commands. Section~\ref{sec:switch} tests how the expert uses the task tokens.

\subsection{Joint training and closed-loop execution}
Conditioned on $H$ and $G$, the action expert learns to generate a sequence of eight seven-dimensional controls by flow matching~\cite{lipman2022flow}. For a normalized action sequence $A$, Gaussian noise $\epsilon$ and time $\tau$ drawn uniformly from $[0,1]$, the expert takes $A_\tau=(1-\tau)\epsilon+\tau A$ as input and predicts the velocity $A-\epsilon$. We denote the noisy action tokens by $U$ in Table~\ref{tab:mask}.

\paragraph{Seven context tokens for control.}
The future predictor and action expert share a four-layer mixture of transformers (MoT) with width 192 and four attention heads per layer~\cite{fu2026lewam} (Fig.~\ref{fig:arch}c). Four tokens in $H$ and three in $G$ provide the entire observation and instruction context for the action expert. The MoT also contains separate slots for actions and state queries.

Both objectives update shared parameters. At every layer, the attention mask lets history tokens read only one another. State queries use $H$ and demonstrated controls $C$ to predict $\hat Z_{t+2}$, one visual vector per camera. Holding the history and commands fixed therefore leaves the prediction unchanged when the instruction changes. The action expert reads $H$, $G$ and noisy actions, with no access to the clean control tokens or predicted states.

\begin{table}[tb]
\centering
\caption{Attention mask at each transformer layer. Rows specify which keys each query can read. The subscript $\leq i$ allows positions up to and including $i$. All queries ignore padded history tokens.}
\label{tab:mask}
\footnotesize
\begin{tabular*}{\linewidth}{@{\extracolsep{\fill}}lcl@{}}
\toprule
Query group & Tokens & Visible keys\\
\midrule
History $H$ & 4 & $H$\\
State $S$ & 2 & $H,S,C$\\
Task $G$ & 3 & $H,G$\\
Demonstrated control $C_i$ & 2 & $H,C_{\le i}$\\
Noisy action $U_i$ & 8 & $H,G,U_{\le i}$\\
\bottomrule
\end{tabular*}
\end{table}

\paragraph{Joint objective.} We combine the prediction and flow-matching losses with the subspace and region penalties,
\begin{equation*}
\mathcal{L}=\mathcal{L}_{\rm pred}+\mathcal{L}_{\rm flow}+0.04\,\mathcal{L}_{\rm sub}+0.10\,\mathcal{L}_{\rm region}.
\end{equation*}

We train Dots~2 on one A100 for LIBERO. AdamW uses a peak learning rate of $2\times10^{-5}$ for LoRA and $10^{-4}$ for the remaining trainable parameters. We warm up for five epochs, decay the learning rate on a cosine schedule and clip the gradient norm at one.

\paragraph{Closed-loop execution.} At each decision, we compute $H$ and $G$ once. Starting from Gaussian noise, the action expert reuses these seven context inputs across eight Euler steps. Only the action sequence and flow time change between steps. Qwen processes 1,152 visual tokens once per decision. The expert never attends to that sequence directly. The robot executes the first two commands, observes the scene again and recomputes both representations.

\FloatBarrier
\section{Experiments}
We evaluate Dots~2 on LIBERO and measure how many parameters it trains in the downstream network and the language model. We then examine two complementary changes. In simulation, the robot starts from the same scene with different instructions. On TR2, the scene changes during execution while the instruction stays fixed.

\subsection{Closed-loop performance on LIBERO}\label{sec:fit}
\paragraph{Evaluation protocol.} We evaluate 40 LIBERO tasks~\cite{liu2023libero} seen in training. Each policy runs from 50 initial states per task with two seeds (4,000 trials) and replans every two commands. Dots~2 uses base seeds 0 and 100,000 and a 600-step limit after ten warm-up steps.

\begin{table}[t]
\centering
\caption{\textbf{Closed-loop success on LIBERO.} Each suite comprises 1,000 trials. The last column gives the difference in percentage points. Dots uses ResNet-18~\cite{pan2026dots} and Dots~2 uses V-JEPA 2.1.}
\label{tab:success}
\small\setlength{\tabcolsep}{3pt}
\begin{tabular*}{\linewidth}{@{\extracolsep{\fill}}lrrr@{}}
\toprule
Suite & Dots (\%) & Dots~2 (\%) & Difference \\
\midrule
Spatial & 90.4 & 96.0 & $+5.6$ \\
Object & 95.8 & 98.5 & $+2.7$ \\
Goal & 88.5 & 88.2 & $-0.3$ \\
LIBERO-10 & 64.8 & 86.3 & $+21.5$ \\
\midrule
Overall & 84.875 & 92.250 & $+7.375$ \\
\bottomrule
\end{tabular*}
\end{table}

\paragraph{Training and checkpoint selection.} We train Dots~2 once for 60 epochs (15,000 updates, batch size 64, seed 3072), using 45 demonstrations per task for training and five for validation. Action loss on 160 fixed validation windows is lowest at epoch 59. We compare this checkpoint with the published Dots checkpoint selected on 960 windows~\cite{pan2026dots}. Dots averaged $81.88\pm2.63$\% across three training runs.

\paragraph{Comparison with JEPA-Dots.} Dots~2 completes 3,690 of 4,000 trials, compared with 3,395 for Dots (Table~\ref{tab:success}). The long-horizon suite, LIBERO-10, accounts for 215 of the 295 additional successes. On Goal, Dots~2 completes three fewer trials. The policies differ in pretraining, language inputs, queries and region supervision, so the comparison cannot isolate the controller's contribution.

\begin{figure}[t]
\centering
\begin{tikzpicture}[x=.0041\linewidth,y=1pt,font=\sffamily\fontsize{8}{9}\selectfont,inner sep=0pt]
\node[anchor=west,font=\sffamily\bfseries\footnotesize,text=Ink] at (0,123) {LIBERO-10 task};
\node[anchor=east,font=\sffamily\bfseries\footnotesize,text=Ink] at (241,123) {Successes out of 100};
\foreach \y/\task/\score in {109/Stove and moka pot/98,97/Bowl in drawer and close/92,85/Mug in microwave and close/72,73/Two pots to stove/67,61/Soup and cheese/98,49/Soup and tomato sauce/88,37/Cheese and butter/97,25/Two mugs to two plates/85,13/Mug and pudding/74,1/Book in caddy/92}{
\node[anchor=west,text=Ink] at (0,\y) {\task};
\fill[Fine!55] (117,{\y-2.7}) rectangle (217,{\y+2.7});
\fill[Accent] (117,{\y-2.7}) rectangle ({117+\score},{\y+2.7});
\node[anchor=east,text=Ink] at (241,\y) {\score};}
\end{tikzpicture}
\caption{\textbf{Dots~2 on individual LIBERO-10 tasks.} Each bar counts successful trials across 50 initial states and two evaluation seeds. All ten tasks use the same checkpoint and control horizon.}
\label{fig:long}
\end{figure}

\paragraph{Variation across tasks and starts.} Dots~2 completes 863 of 1,000 LIBERO-10 trials. Success ranges from 67 to 98 out of 100 trials per task (Fig.~\ref{fig:long}).

In a post hoc grouping of six tasks with two placements, Dots~2 succeeds in 509 of 600 trials. The outcome labels do not identify which placement failed.

Across 500 starts, Dots~2 succeeds twice from 383, once from 97 and never from 20. It completes 643 trials by step 300 and 853 by step 500. Ten more succeed in the final 100 steps.

\subsection{Size of the downstream controller}\label{sec:budget}
In the two-camera setup, Qwen processes 1,152 visual tokens once per decision (Fig.~\ref{fig:arch}a). The action expert receives seven context tokens and reuses them as it refines the action sequence.

\begin{table}[!b]
\centering
\caption{\textbf{Trainable parameters}}
\label{tab:budget}
\footnotesize\setlength{\tabcolsep}{2pt}
\begin{tabular*}{\linewidth}{@{\extracolsep{\fill}}lr@{}}
\toprule
Component & Parameters (M) \\
\midrule
Shared visual adapter & 2.26 \\
Spatial projection and robot state encoder & 0.31 \\
Cross-view task readout & 0.69 \\
Joint prediction and control module & 4.61 \\
\midrule
\textbf{Downstream network} & \textbf{7.87} \\
Qwen LoRA adapters & 4.33 \\
\midrule
Total trainable & 12.20 \\
\bottomrule
\end{tabular*}
\end{table}

The downstream network has 7.87M parameters (Table~\ref{tab:budget}). Forming $H$ and $G$ takes 3.26M. The other 4.61M cover the four shared transformer layers, token embeddings, projections and both output heads.

Including 4.33M Qwen adapter parameters, we train 12,195,045 of 812,438,565 parameters (1.50\%). We count shared weights once and exclude optimizer states and buffers. The frozen backbones and projector still run at inference, so these counts do not establish a latency advantage.

\subsection{Changing the goal from a fixed start}\label{sec:switch}
Does the seven-token interface preserve enough information for the instruction to change the robot's first action sequence? The standard bowl-to-plate and bowl-to-stove tasks in LIBERO have different initial scenes. We restore each of the first five bowl-to-plate scenes twice, once for each instruction, matching the initial images, robot state and action noise. Neither goal is satisfied at reset. Each rollout has a 500-step limit and is scored against the requested destination. We exclude these ten trials from Table~\ref{tab:success}.

\begin{figure}[t]
\centering
\begin{tabular}{@{}c@{\hspace{.028\linewidth}}c@{}}
\footnotesize\textbf{Plate instruction} & \footnotesize\textbf{Stove instruction}\\[2pt]
\includegraphics[width=.48\linewidth]{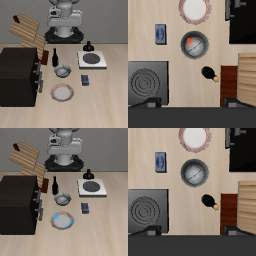}&\includegraphics[width=.48\linewidth]{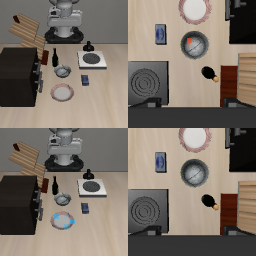}
\end{tabular}
\caption{\textbf{Two instructions from the same initial scene.} Each panel shows the external and wrist views at the first decision for start~0. Rows show attention for the object (red) and goal (blue). Each overlay is scaled to its own peak.}
\label{fig:switch}
\end{figure}

Dots~2 places the bowl on the requested surface in all ten trials. The mean Euclidean distance between the two normalized eight-step action sequences at the first decision is 0.9073. With the physical history $H$ and the initial noise fixed, the instruction can affect the first sequence only through the three task tokens $G$. This comparison establishes that the expert responds to the instruction before the robot moves.

\paragraph{What the goal query selects.} We sum the goal query's attention weights inside the requested region across both cameras and average over the five starts (Fig.~\ref{fig:switch}). The plate receives a mean mass of 0.9984 when requested. The stove receives only $1.67\times10^{-4}$ when requested, despite covering more patches on average (62.6 versus 50.2). Only the plate received region supervision.

The robot thus reaches the stove even when the initial attention map gives it little weight. The task tokens also carry the query vectors and the instruction summary (Eq.~\eqref{eq:lookup}), and the robot observes the scene again after every two commands. The initial attention map alone cannot explain the eventual placement~\cite{jain2019attention}. The matched trials establish sensitivity to $G$ as a whole and leave the contributions of its individual signals unresolved.

\begin{figure*}[t]
  \centering
  \begingroup\sffamily
  \newcommand{\trTwoKeyframe}[4]{%
    \begin{minipage}[t]{#1\linewidth}
      \raggedright#2\par
      \vspace{1pt}{\scriptsize\bfseries #3\strut\par}
      {\scriptsize #4\,s\strut\par}
    \end{minipage}}
  \noindent\makebox[\linewidth][l]{\small\bfseries (a) Response to a displaced target}\par
  \vspace{2pt}\noindent
  \trTwoKeyframe{.244}{\includegraphics[width=\linewidth]{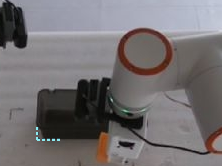}}{Carrying block}{61.99}\hfill
  \trTwoKeyframe{.244}{\includegraphics[width=\linewidth]{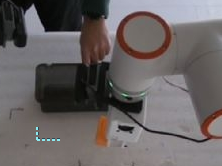}}{Frame moved}{65.11}\hfill
  \trTwoKeyframe{.244}{\includegraphics[width=\linewidth]{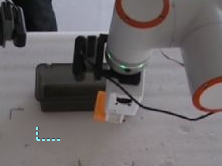}}{Approaches moved frame}{69.20}\hfill
  \trTwoKeyframe{.244}{\includegraphics[width=\linewidth]{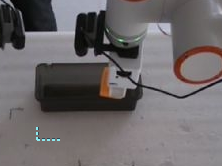}}{Reaches frame rim}{73.79}\par
  \vspace{6pt}
  \noindent\makebox[\linewidth][l]{\small\bfseries (b) Regrasp after dropping the pen}\par
  \vspace{2pt}\noindent
  \trTwoKeyframe{.194}{\includegraphics[width=\linewidth]{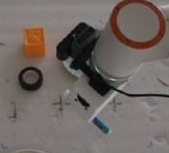}}{Pen lifted}{35.01}\hfill
  \trTwoKeyframe{.194}{\includegraphics[width=\linewidth]{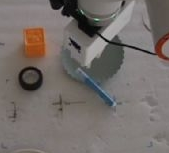}}{Pen slips free}{44.41}\hfill
  \trTwoKeyframe{.194}{\includegraphics[width=\linewidth]{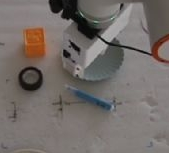}}{Pen on table}{45.99}\hfill
  \trTwoKeyframe{.194}{\includegraphics[width=\linewidth]{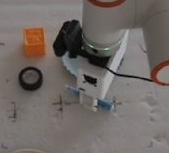}}{Gripper returns}{54.00}\hfill
  \trTwoKeyframe{.194}{\includegraphics[width=\linewidth]{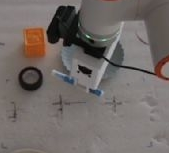}}{Pen lifted again}{58.79}\par
  \endgroup
  \caption{\textbf{Target following and regrasping on TR2.} The fixed camera above the workspace captures two independent trials. (a) In task~2, the right gripper carries the block toward the relocated frame. The dashed mark indicates the original position of one corner of the frame. (b) In task~0, the right gripper returns to the dropped pen and lifts it again. Times are relative to the first inference request in each trial.}
  \label{fig:tr2-policy}
\end{figure*}

\subsection{Closed-loop evaluation of Dots~2 on TR2}\label{sec:discussion}
In LIBERO, we varied the instruction for a fixed initial scene. On TR2, our dual-arm platform, we kept the instruction fixed and examined how Dots~2 responded to changes during execution.

\paragraph{Training setup.} We collected approximately 500 demonstrations per task and trained a separate Dots~2 policy from scratch for each of the two instructions. Both policies receive images at 5\,Hz from three cameras, one facing the workspace from above and one on each wrist. Each policy predicts an $8\times20$ action chunk comprising eight successive 20-dimensional commands for the two arms. We normalize each action dimension separately at each prediction step.

We trained each policy for 21,360 optimizer updates using BF16 and random seed~7. Accumulating gradients over eight batches of eight examples gave a global batch size of~64.

\paragraph{Following a displaced target.} In Fig.~\ref{fig:tr2-policy}(a), the instruction was ``Place the orange building block, black round tape, and blue marker into the black frame.'' While the right gripper held the orange block, the operator moved the black frame. The arm changed course, bringing the block to the rim of the frame at its new location.

\paragraph{Regrasping after a drop.} In Fig.~\ref{fig:tr2-policy}(b), the instruction was ``Put the pen and battery in the small flower-shaped plate, and place the blocks and rubber bands in the large round plate.'' The blue pen slipped from the right gripper after the initial lift and fell beside the plate. The gripper returned to the fallen pen, grasped it and lifted it again.

These trials show two forms of closed-loop control. Dots~2 adjusted the path of an ongoing movement when the target moved and repeated an earlier step of the task when the grasp failed.

The pen's appearance changed little as it slipped, yet it no longer moved with the gripper. This distinction between appearance and motion motivates the Content--Structure extension of Dots~2.

\section{A Content--Structure Extension of Dots~2}\label{sec:action}
Consider two rollouts in which the robot raises its arm along the same path. With a secure grasp the bottle rises with the gripper. With the fingers open it stays on the table. Both predictions should preserve the bottle's color, but the color should appear at a different location in each predicted scene. This gives us a way to test whether a predictor can reuse an object's appearance as its motion changes.

We explore this question in a Content--Structure extension of Dots~2. The design assigns appearance values to \emph{Content} and the selection of source and destination regions to \emph{Structure}. We test this division of labor in a separate V-JEPA Policy predictor~\cite{zhang2026policy}, whose future queries can also depend on the instruction. The following experiments measure changes in predicted features under different commands. They do not evaluate the action expert from Fig.~\ref{fig:arch}.

\subsection{Reusing appearance across predicted outcomes}
\begin{figure*}[t]
\centering
\includegraphics[width=.99\textwidth]{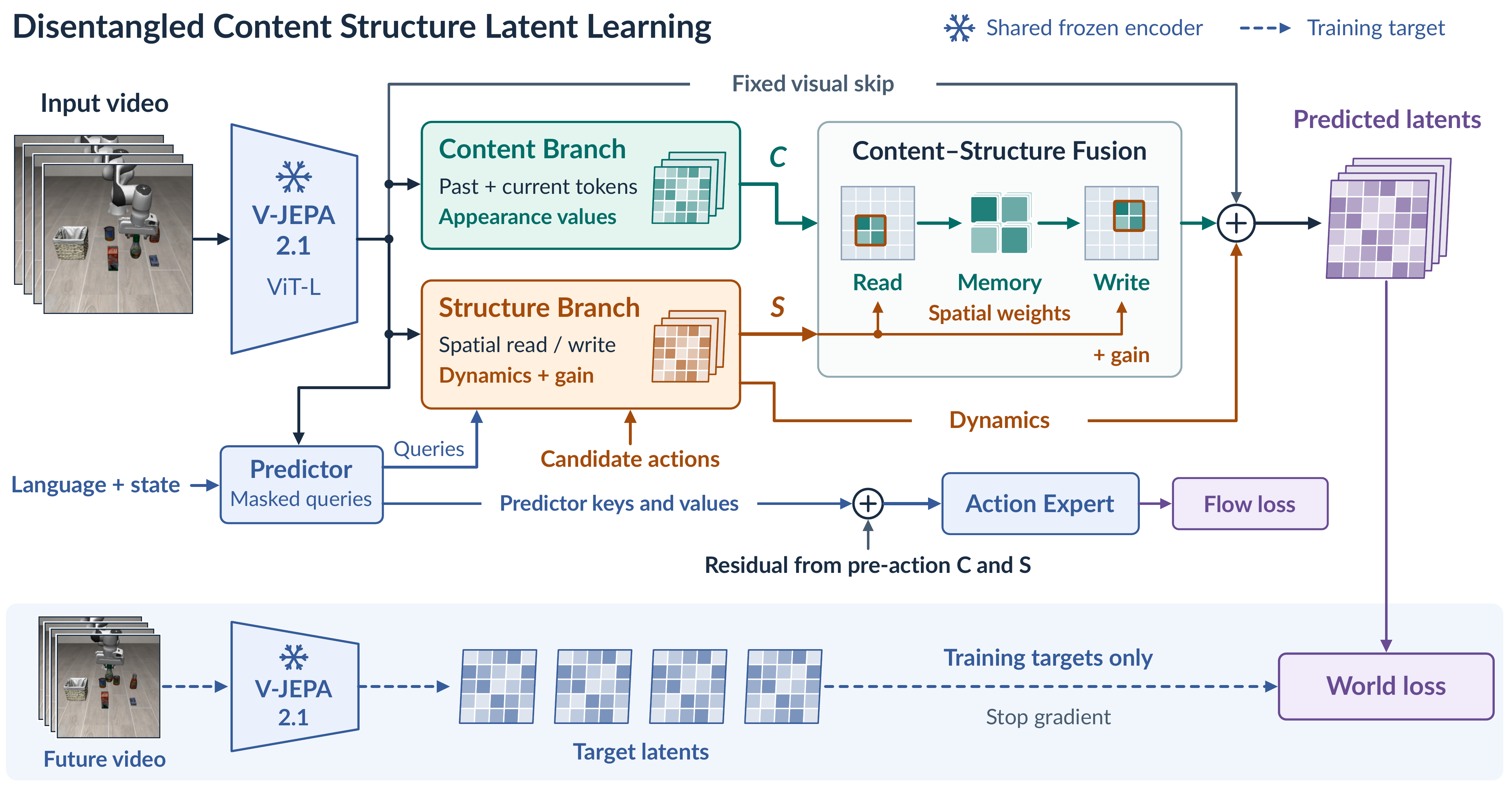}
\caption{\textbf{Proposed Content--Structure extension of Dots~2.} For one camera, the diagram shows how Structure selects appearance features from Content and places them in the predicted scene. The action expert uses features available before the predictor receives candidate commands. Future frames provide training targets.}\label{fig:cs-overview}
\end{figure*}
A frozen V-JEPA 2.1 ViT-L encoder maps video from the front and wrist cameras to a $14\times14$ grid of tokens per view (Fig.~\ref{fig:cs-overview}). The Content branch computes appearance values $C$ from past and current observations, so changing the candidate command leaves $C$ unchanged. The Structure branch uses the current image features to compute spatial weights $R$ that select where to read these values.

To predict where the object will move, a masked predictor forms four grids of future queries conditioned on the instruction and robot state. These queries and a sequence $a$ of 32 seven-dimensional commands determine the spatial write weights $W_a$, a gain $g_a$ for each channel and a residual dynamics term $D_a$.

For each view, we pool the appearance values into four memory slots using the normalized read weights $R$. With a fixed visual skip connection $B$ and projection $P$, the memory and the predicted features are
\begin{align}
 M &= \operatorname{norm}(R)^{\top}C,\notag\\
 \widehat Z_a &= B+D_a+P\!\left[g_a\odot(W_a\widetilde M)\right].\label{eq:appearance-write}
\end{align}
Each slot in $\widetilde M$ combines its own view's slot (75\%) with the mean of the other view's slots (25\%). Four weights per patch refine the spatial footprint of each token. In Eq.~\eqref{eq:appearance-write}, changing $W_a$ can move a fixed set of appearance values to new locations. To test the contribution of those values, we exchange $C$ between demonstrations before pooling. Exchanging the entire memory $M$ would also import the influence of the other demonstration's read weights $R$.

\paragraph{Training with sparse region labels.} The action expert receives the predictor's keys and values and a residual computed from both branches before candidate commands enter. The frozen encoder supplies targets from future frames, with gradients stopped at the targets. We train the readout for 400 updates and then jointly adapt the predictor, readout, policy adapter and action expert for 80 updates.

The joint objective adds a prediction loss with weight 0.1 to the action flow-matching loss. Training examples combine two gripper commands with two object colors. We penalize errors in the future features, in their response to each intervention and in the interaction between interventions. The interaction measures how the effect of changing color varies with the command. We also supervise the spatial extent of the changes. A region teacher trained on 16 annotated masks provides soft masks for both recoloring and spatial supervision. Inference requires no region labels, future frames or additional RGB projection.

To assess how the two uses of the masks affect prediction, we replaced the teacher's estimates with ground-truth regions one use at a time on 50 starts held out during adaptation. Using ground truth for recoloring reduced the front-view interaction error by 0.02902. Using it for spatial supervision reduced the error in the predicted difference between commands within the target region by 0.00416. We use the teacher for both purposes in the remaining experiments.

\subsection{Testing the roles of Content and Structure}
Observations alone generally admit multiple factorizations~\cite{locatello2019assumptions}. Paired examples can make the roles of individual features easier to interpret by holding some factors fixed~\cite{locatello2020weak}. For each LIBERO-Object start, we run the same sequence of commands on all six arm channels twice. We replay the demonstrated gripper commands in one rollout and keep the gripper open in the other. Recoloring the object in both rollouts yields two appearances for each observed trajectory. The predictor has no access to the region labels used for scoring.

To test whether maintaining separate branches helps, we compare against a model that merges its visual features before computing the appearance values, spatial weights, gains and residual dynamics. Both models have 759,561 readout parameters and 599,896,784 trainable parameters during joint adaptation. They use the same training examples, supervision and update schedule.

\begin{figure*}[t]
\centering
\includegraphics[width=.99\textwidth]{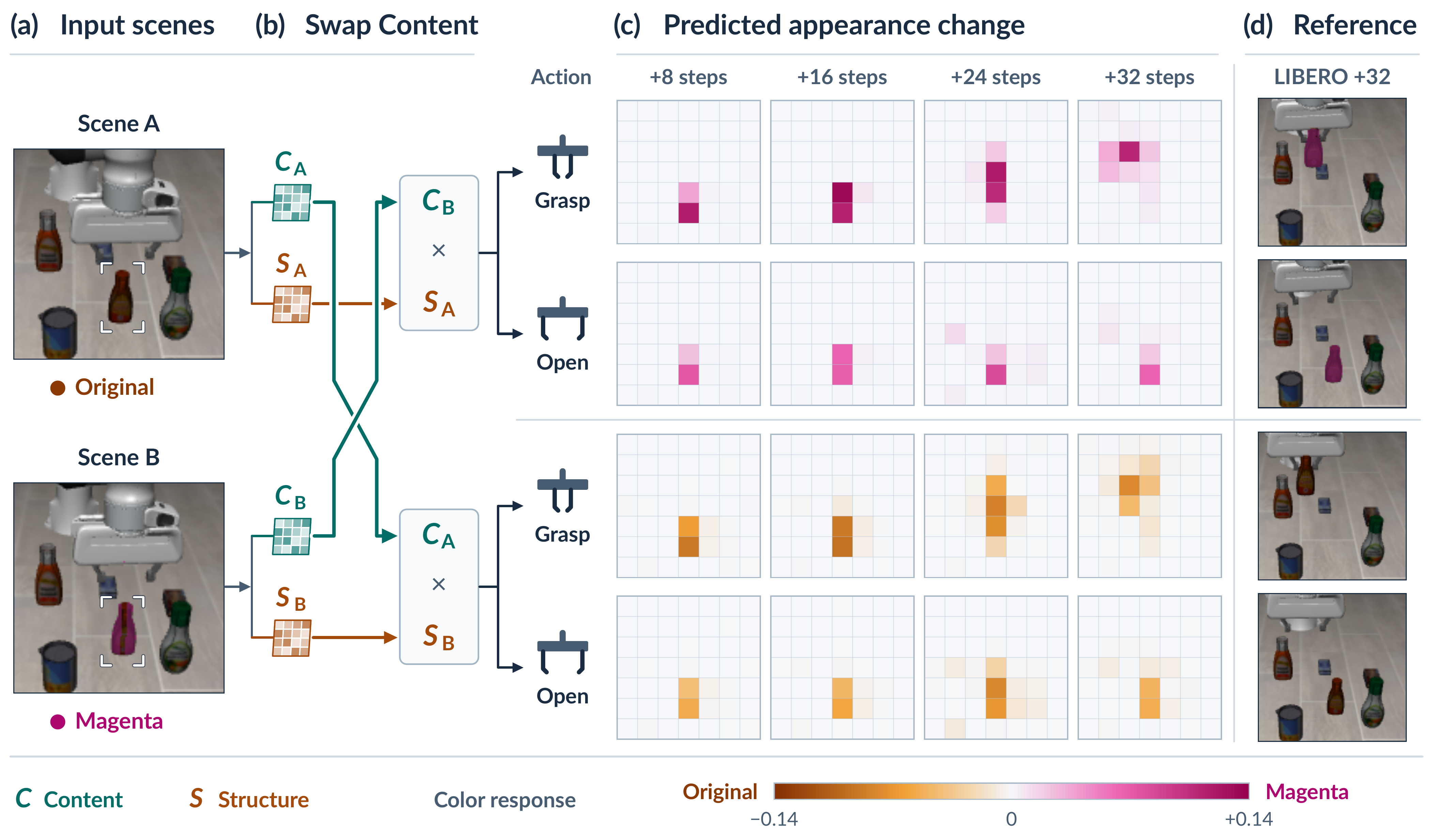}
\caption{\textbf{Exchanging bottle appearance between demonstrations.} We swap Content values in both directions while keeping each episode's spatial weights and visual skip connection fixed. The maps show signed changes in predicted features along a color direction estimated from the other nine tasks. The last column shows the observed outcomes. We selected this pair after scoring to illustrate both directions of transfer.}\label{fig:cs-swap}
\end{figure*}

\paragraph{Swapping appearance and spatial weights.} We first hold the visual skip connection fixed and measure how well each branch transfers a color change. A prediction of zero change gives a relative error of 1. Swapping Content alone yields 0.94435, while swapping Structure alone yields 1.02288. We then examine sensitivity to position. Using read and write weights from an object displaced by 45\,mm instead of 5\,mm raises the front-view error in the predicted difference between commands by 0.00309.

Across the four combinations of color and command, substituting the other color's Content values raises the mean squared error (MSE) in the object region by 0.01025. Supplying the other command to Structure raises it by 0.11637. The single-stream model is also sensitive to these mismatches. We therefore compare the models directly on how well they reuse features from a different demonstration.

\paragraph{Appearance transfer between demonstrations.} Figure~\ref{fig:cs-swap} shows the result of exchanging bottle appearance between demonstrations 16 and 34. Each demonstration retains its own spatial weights. When the gripper lifts the bottle, the predicted color change follows it upward. When the gripper stays open, the change remains near the table. The four prediction times share a color scale estimated from 27 starts on the other nine tasks.

For the quantitative comparison we use 30 additional starts, three from each of ten tasks. Within each task, each start can receive appearance from either of the other two, giving 60 directed pairs in total. We include failed grasps. These starts are new to this analysis, although the parent policy had access to the demonstrations during training.

\begin{table}[tb]
\centering
\caption{\textbf{Relative error in the predicted color change at the object's final location.} Lower values indicate better transfer. Both models use the same frozen targets. Cross-episode swaps exchange appearance values before pooling and retain each episode's read weights.}\label{tab:cs-transfer}
\footnotesize\begin{tabular*}{\linewidth}{@{\extracolsep{\fill}}lrr@{}}\toprule
Evaluation & Two branches & Single stream\\\midrule
Same start, grasp & 0.93059 & 0.94137\\
Same start, open & 0.94219 & 0.94921\\
Cross-episode, grasp & 0.93673 & 0.94658\\
Cross-episode, open & 0.94351 & 0.95273\\\bottomrule
\end{tabular*}
\end{table}

For both commands, the two-branch predictor has lower error in the predicted color change at the object's final location (Table~\ref{tab:cs-transfer}). Pooling target and residual energies across commands gives cross-episode errors of 0.93861 and 0.94829 for the two-branch and single-stream models, respectively. The paired reduction is 0.00967 (95\% interval $[0.00703,0.01204]$). We average over the two sources for each receiving episode and resample the ten paired tasks 20,000 times. This interval describes variation across tasks with the trained weights fixed.

The two-branch model also has lower error when the appearance comes from the same scene. Both models incur a similar penalty when switching to another demonstration. The difference in cross-episode error therefore includes a difference in baseline prediction accuracy.

\paragraph{Recombination after accounting for baseline error.} We hold the command fixed and use Structure from the other color condition. Within the same object region, we subtract each model's original prediction MSE from its MSE after the swap. On the 30 additional starts, the swap increases MSE by 0.001396 for the two-branch model and 0.002011 for the single stream. The paired reduction is 0.000616 $[0.000282,0.000995]$. On 50 replayed starts the reduction is 0.000621 $[0.000372,0.000902]$. Most of the 0.003091 gap in MSE after recombination is already present before the swap.

\paragraph{Prediction under alternative commands.} A model that transfers color accurately may still underestimate how much the gripper command changes the scene. We therefore compare the predicted difference between the two commands with the corresponding difference in observed future features. Relative error is slightly higher for the two-branch predictor than for the single stream (0.83698 versus 0.83128). This comparison measures a change in visual features at a given start. Estimating $\Delta_g$ would additionally require evaluating the two outcomes against the same task objective.

Both architectures complete 30 of 30 closed-loop trials on LIBERO-Object in one run and 28 of 30 in the other. The swaps support partial specialization for appearance transfer within similar layouts and object types. We see no corresponding advantage in the command comparison or in task completion.

\FloatBarrier
\section{Conclusion}
Dots~2 separates the physical history used for prediction from the task information used to select actions. In the two-camera LIBERO setup, the action expert reads four history tokens and three task tokens. This gives the robot a way to use pretrained visual and language features through a 7.87M-parameter downstream network, including a 4.61M-parameter module shared by prediction and control.

The largest gains over JEPA-Dots occur on long-horizon LIBERO tasks. This comparison evaluates the complete policies. In matched scenes, changing only the requested destination changes the first action sequence through the task tokens and leads to different placements. On TR2, we observed a change of course after a target moved and a second grasp after a pen slipped. In a separate predictor, the Content--Structure extension improves appearance transfer across similar demonstrations without improving predictions of command effects or closed-loop success.

To test transfer, we would hold out object--goal pairs, show each object and goal separately during training, and evaluate the unseen combinations from new viewpoints. Varying the demonstration and compute budgets would quantify the cost of transfer, accounting separately for pretraining.

In the shelf example, we could vary surface finish and edge position independently, then compare immediate release with repositioning at each location. Repeated trials would identify where the preferred action reverses (Sec.~\ref{sec:position}). We could measure how closely the policy tracks that boundary and whether the boundary shifts with appearance alone.

The same trials could also measure how well a probabilistic predictor estimates the chance of a successful release. At each position, the predicted probability can be compared with the observed frequency of success.

\FloatBarrier
\begingroup
\fontsize{9.2}{10.7}\selectfont
\let\oldbib\thebibliography
\renewcommand{\thebibliography}[1]{\oldbib{#1}\setlength{\itemsep}{1.8pt}\setlength{\parsep}{0pt}\setlength{\rightskip}{0pt plus 1.3em}}

\input{main.bbl}
\endgroup
\end{document}

%% file: authors.tex
\hypersetup{pdfauthor={Xianhao Pan, Hanchao Li, Yunxin Liu, Jiankai Sun, Luhui Hu}}
\newcommand{\authorline}{%
  {\fontsize{11.5}{14}\selectfont
   Xianhao Pan\textsuperscript{1}\quad
   Hanchao Li\textsuperscript{1}\quad
   Yunxin Liu\textsuperscript{2}\quad
   Jiankai Sun\textsuperscript{3}\quad
   \renewcommand{\thefootnote}{*}%
   \hypersetup{linkcolor=black}%
   Luhui Hu\textsuperscript{1}\footnotemark\par}%
  \vspace{3pt}%
  {\normalsize \textsuperscript{1}Z Robotics\qquad
   \textsuperscript{2}Tsinghua University\qquad
   \textsuperscript{3}Stanford University\par}%
}

\newcommand{\correspondingauthornote}{%
  \begingroup
    \let\footnotesize\scriptsize
    \renewcommand{\thefootnote}{*}%
    \footnotetext{Corresponding author.}%
  \endgroup
  \setcounter{footnote}{0}%
}

%% file: sections/architecture.tex
\begin{figure*}[t]
\centering
\resizebox{\textwidth}{!}{\input{fig/dots2_architecture}}
\caption{\textbf{Compact dual-latent control in JEPA Dots~2.} (a) Qwen interprets the instruction using both current views. (b) Four tokens $H$ encode physical history. Object and goal queries read the two views before spatial pooling. Their outputs $g_{\mathrm{obj}}$ and $g_{\mathrm{dst}}$ join the instruction summary $m$ to form three task tokens $G$. (c) During training, the future predictor uses $H$ and two demonstrated actions to predict visual features at $t+2$. The action expert uses all seven context tokens at each flow step without reading the forecast.}
\label{fig:arch}
\end{figure*}

%% file: fig/dots2_architecture.tex
\begingroup%
\ifdefined\DotsChinese%
  \def\dtxt#1#2{#2}%
  \def\dtype{\sffamily}%
\else%
  \def\dtxt#1#2{#1}%
  \def\dtype{\fontfamily{phv}\selectfont}%
\fi%
\linespread{1}\selectfont%
\def\dsize#1#2{\dtype\fontsize{#1}{#2}\selectfont}%
\definecolor{dInk}{HTML}{17334D}%
\definecolor{dSlate}{HTML}{465E71}%
\definecolor{dLine}{HTML}{94A9B9}%
\definecolor{dGrey}{HTML}{F3F6F8}%
\definecolor{dH}{HTML}{056798}%
\definecolor{dHF}{HTML}{E7F4FA}%
\definecolor{dG}{HTML}{AD490B}%
\definecolor{dGF}{HTML}{FFF1E3}%
\definecolor{dP}{HTML}{554C86}%
\definecolor{dPF}{HTML}{F3F1FA}%
\begin{tikzpicture}[x=1pt,y=-1pt,inner sep=0pt,outer sep=0pt,
 line cap=round,line join=round,
 every node/.style={align=center,text=dInk,font=\dsize{13.4}{15.5}},
 title/.style={font=\dsize{14.7}{17}\bfseries},
 db/.style={font=\dsize{13.6}{15.5}\bfseries},
 ds/.style={font=\dsize{12.7}{14.8},text=dSlate},
 link/.style={draw=#1,line width=1.18pt,rounded corners=2.6pt,-{Stealth[length=5.8pt,width=5.2pt]}},
 modbox/.style={draw=dLine,fill=white,line width=.9pt,rounded corners=4pt},
 phys/.style={draw=dH!84,fill=dHF,line width=1pt,rounded corners=4pt},
 task/.style={draw=dG!84,fill=dGF,line width=1pt,rounded corners=4pt}]
\draw[fill=dGrey,draw=dLine!55,line width=.85pt,rounded corners=7pt] (0,10) rectangle (236,279);
\draw[draw=dInk!80,line width=1.27pt,rounded corners=7pt] (249,10) rectangle (904,279);
\node[font=\dsize{15.7}{18}\bfseries,fill=white,inner xsep=10pt] at (576.5,10)
 {\dtxt{JEPA Dots 2\enspace$\cdot$\enspace Compact downstream architecture}{JEPA Dots 2\enspace$\cdot$\enspace 紧凑型下游架构}};
\draw[dLine!70,line width=.8pt] (620,26)--(620,267);
\node[title,text=dSlate] at (118,35) {\dtxt{(a) Pretrained perception}{(a) 预训练感知模块}};
\node[title] at (434,35) {\dtxt{(b) Dual-latent representation}{(b) 双潜空间表征}};
\node[title] at (762,35) {\dtxt{(c) Joint prediction and control}{(c) 联合预测与控制}};
\foreach \xx/\xl/\xr in {26/0/128,67/128/0}{
  \draw[draw=dLine,fill=white,line width=.72pt] (\xx-16,79) rectangle ++(33,33);
  \node[draw=dSlate,line width=.44pt] at (\xx+4,100) {\includegraphics[trim={\xl bp 0bp \xr bp 128bp},clip,width=33pt]{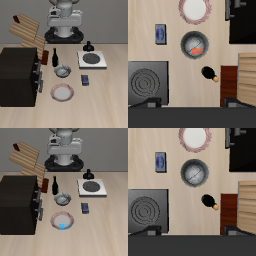}};
}
\node[ds] at (49,137) {\dtxt{Two views\\at $t{-}1$ and $t$}{双视角图像\\每个视角两帧}};
\draw[link=dSlate] (89,100)--(108,100);
\foreach \yy/\ztext in {100/{V-JEPA 2.1},158/{Visual Projector},216/{Qwen 2.5}}{
  \draw[modbox] (108,\yy-18) rectangle (225,\yy+18);
  \node[db] at (166.5,\yy) {\ztext};
}
\draw[link=dSlate] (166.5,118)--(166.5,140);
\draw[link=dSlate] (166.5,176)--(166.5,198);
\node at (47,216) {\dtxt{Instruction}{任务指令}};
\draw[link=dSlate] (85,216)--(108,216);
\draw[link=dSlate] (225,100)--(263,100);
\draw[modbox] (263,78) rectangle (343,122);
\node[db] at (303,100) {\dtxt{Dense\\adapter}{稠密适配器}};
\draw[link=dH] (343,100)--(362,100);
\draw[phys] (362,78) rectangle (472,122);
\node[db,text=dH] at (417,100) {\dtxt{Spatial pooling\\\& projection}{空间池化与投影}};
\draw[link=dH] (472,100)--(486,100);
\draw[draw=dH,fill=white,line width=1.05pt] (495,100) circle (9pt);
\draw[dH,line width=1.24pt] (490.6,100)--(499.4,100) (495,95.6)--(495,104.4);
\node[ds] at (495,150) {\dtxt{Proprioceptive\\embedding}{本体状态嵌入}};
\draw[link=dSlate] (495,130)--(495,109);
\draw[link=dH] (504,100)--(521,100);
\node[db,text=dH] at (552,70) {\dtxt{Physical history $H$}{物理历史 $H$}};
\foreach \xx in {532,551,570,589}{
 \fill[dH,rounded corners=2pt] (\xx-7.5,87) rectangle ++(15,26);
}
\draw[link=dG] (303,122)--(303,191);
\draw[link=dSlate] (225,216)--(263,216);
\draw[task] (263,191) rectangle (472,241);
\node[db,text=dG] at (367.5,207) {\dtxt{Cross-view readout}{跨视角读出}};
\node[ds,text=dG] at (367.5,226) {\dtxt{Object and goal queries}{物体查询与目标查询}};
\node[db,text=dG] at (555,186) {\dtxt{Task tokens $G$}{任务表征 $G$}};
\draw[link=dG] (472,216)--(502,216);
\foreach \xx/\tok in {521/{g_{\mathrm{obj}}},556/{g_{\mathrm{dst}}},591/{m}}{
 \draw[fill=dGF,draw=dG!81,rounded corners=3.2pt,line width=1pt] (\xx-15,202) rectangle ++(30,28);
 \node[font=\dsize{14.4}{16},text=dG] at (\xx,216) {$\tok$};
}
\draw[link=dG] (166.5,234)--(166.5,261)--(591,261)--(591,230);
\node[ds,text=dG,fill=white,inner xsep=6pt] at (368,261) {\dtxt{Mean instruction embedding}{指令表征均值}};
\draw[draw=dP!58,fill=dPF,line width=.9pt,rounded corners=6pt] (643,71) rectangle (787,247);
\draw[phys,fill=white] (651,81) rectangle (779,119);
\node[db,text=dH] at (715,100) {\dtxt{Future predictor}{未来预测器}};
\node[title,text=dP] at (715,157) {\dtxt{Masked MoT}{掩码 MoT}};
\draw[task,fill=white] (651,193) rectangle (779,239);
\node[db,text=dG] at (715,208) {\dtxt{Action expert}{动作专家}};
\node[ds,text=dG] at (715,225) {\dtxt{Flow matching}{流匹配}};
\draw[link=dH] (601,100)--(651,100);
\draw[link=dH] (631,100)--(631,205)--(651,205);
\fill[dH] (631,100) circle (2.3pt);
\draw[link=dG] (609,216)--(651,216);
\node[ds] at (747,57) {\dtxt{Demonstrated actions (training only)}{示范动作（仅训练时使用）}};
\draw[link=dH,dash pattern=on 3pt off 2.5pt] (715,65)--(715,81);
\node[ds] at (724,264) {\dtxt{Noisy actions $A_\tau$, time $\tau$}{加噪动作 $A_\tau$，时间 $\tau$}};
\draw[link=dG] (715,255)--(715,239);
\draw[link=dH] (779,100)--(802,100);
\node[db,text=dH] at (852,100) {\dtxt{Predicted\\visual latents\\$\hat{Z}_{t+2}$}{未来视觉表征\\$\hat{Z}_{t+2}$}};
\draw[link=dG] (779,216)--(802,216);
\node[db,text=dG] at (852,216) {\dtxt{Action\\chunk}{动作序列}};
\end{tikzpicture}%
\endgroup%

%% file: main.bbl
\begin{thebibliography}{10}

\bibitem{lecun2022}
Yann LeCun.
\newblock {A Path Towards Autonomous Machine Intelligence}.
\newblock \href{https://openreview.net/pdf?id=BZ5a1r-kVsf}{OpenReview, position
  paper, version 0.9.2}, 2022.

\bibitem{assran2023ijepa}
Mahmoud Assran, Quentin Duval, Ishan Misra, Piotr Bojanowski, Pascal Vincent,
  Michael Rabbat, Yann LeCun, and Nicolas Ballas.
\newblock {Self-Supervised Learning from Images with a Joint-Embedding
  Predictive Architecture}.
\newblock \href{https://arxiv.org/abs/2301.08243}{arXiv:2301.08243}, 2023.

\bibitem{bardes2024vjepa}
Adrien Bardes, Quentin Garrido, Jean Ponce, Xinlei Chen, Michael Rabbat, Yann
  LeCun, Mahmoud Assran, and Nicolas Ballas.
\newblock {Revisiting Feature Prediction for Learning Visual Representations
  from Video}.
\newblock \href{https://arxiv.org/abs/2404.08471}{arXiv:2404.08471}, 2024.

\bibitem{assran2025vjepa2}
Mido Assran, Adrien Bardes, David Fan, Quentin Garrido, Russell Howes, Mojtaba
  Komeili, Matthew Muckley, Ammar Rizvi, Claire Roberts, Koustuv Sinha, et~al.
\newblock {V-JEPA 2: Self-Supervised Video Models Enable Understanding,
  Prediction and Planning}.
\newblock \href{https://arxiv.org/abs/2506.09985}{arXiv:2506.09985}, 2025.

\bibitem{maes2026lewm}
Lucas Maes, Quentin {Le Lidec}, Damien Scieur, Yann LeCun, and Randall
  Balestriero.
\newblock {LeWorldModel: Stable End-to-End Joint-Embedding Predictive
  Architecture from Pixels}.
\newblock \href{https://arxiv.org/abs/2603.19312}{arXiv:2603.19312}, 2026.

\bibitem{pan2026dots}
Xianhao Pan, Chi Li, Hanchao Li, Yunxin Liu, Jiankai Sun, and Luhui Hu.
\newblock {JEPA Dots: Dual-Latent World Model for Language-Guided Robot
  Control}.
\newblock \href{https://arxiv.org/abs/2611.24062}{arXiv:2611.24062}, 2026.

\bibitem{lin2026jepawam}
Yihan Lin, Jiawei He, Shifeng Bao, Chen Zhao, Yang Li, Xiaobo Wang, Yan Wang,
  Cheng Chi, and Jing Zhang.
\newblock {JEPA-WAM: Learning Vision-Language-Action Policies with
  Joint-Embedding World Modeling}.
\newblock \href{https://arxiv.org/abs/2608.09381}{arXiv:2608.09381}, 2026.

\bibitem{balestriero2025lejepa}
Randall Balestriero and Yann LeCun.
\newblock {LeJEPA: Provable and Scalable Self-Supervised Learning Without the
  Heuristics}.
\newblock \href{https://arxiv.org/abs/2511.08544}{arXiv:2511.08544}, 2025.

\bibitem{zhao2026sub}
Kai Zhao, Dongliang Nie, Yuchen Lin, Zhehan Luo, Yixiao Gu, Deng-Ping Fan, and
  Dan Zeng.
\newblock {Sub-JEPA: Subspace Gaussian Regularization for Stable End-to-End
  World Models}.
\newblock \href{https://arxiv.org/abs/2605.09241}{arXiv:2605.09241}, 2026.

\bibitem{sun2026sadl}
Junhan Sun, Yigui Feng, Mingzhe Liu, Haoyan Xu, Lei Ye, Ziqi Han, Hanru Bai,
  Yanzhao Zhang, Hao Zhao, and Guofeng Zhang.
\newblock {SADL: On the Demand-Supply Geometry of Representation Collapse}.
\newblock \href{https://arxiv.org/abs/2611.21596}{arXiv:2611.21596}, 2026.

\bibitem{chen2026global}
Tianhao Chen.
\newblock {Why JEPA and LeJEPA Can Fail at Every Global Optimum: A Mathematical
  Impossibility Result for Predictive Representation Learning}.
\newblock \href{https://arxiv.org/abs/2612.26987}{arXiv:2612.26987}, 2026.

\bibitem{villegas2017motion}
Ruben Villegas, Jimei Yang, Seunghoon Hong, Xunyu Lin, and Honglak Lee.
\newblock Decomposing motion and content for natural video sequence prediction.
\newblock In {\em International Conference on Learning Representations}, 2017.

\bibitem{denton2017video}
Emily~L. Denton and Vighnesh Birodkar.
\newblock Unsupervised learning of disentangled representations from video.
\newblock In {\em Advances in Neural Information Processing Systems},
  volume~30, 2017.

\bibitem{finn2016interaction}
Chelsea Finn, Ian Goodfellow, and Sergey Levine.
\newblock Unsupervised learning for physical interaction through video
  prediction.
\newblock In {\em Advances in Neural Information Processing Systems},
  volume~29, 2016.

\bibitem{fu2021abstractions}
Xiang Fu, Ge~Yang, Pulkit Agrawal, and Tommi Jaakkola.
\newblock Learning task informed abstractions.
\newblock In {\em International Conference on Machine Learning}, pages
  3480--3491, 2021.

\bibitem{wang2022denoised}
Tongzhou Wang, Simon Du, Antonio Torralba, Phillip Isola, Amy Zhang, and
  Yuandong Tian.
\newblock Denoised {MDP}s: Learning world models better than the world itself.
\newblock In {\em International Conference on Machine Learning}, pages
  22591--22612, 2022.

\bibitem{zhang2026dila}
Tianqiu Zhang, Muyang Lyu, Yufan Zhang, Fang Fang, and Si~Wu.
\newblock {DiLA}: Disentangled latent action world models.
\newblock In {\em International Conference on Machine Learning}, pages
  157573--157592, 2026.

\bibitem{intactFramework}
Junhan Sun, Qizhao Geng, Jiawei Du, et~al.
\newblock {INTACT}: Isomorphic intent-to-action learning for search-free world
  models.
\newblock arXiv:2607.26056, 2026.

\bibitem{openSolvedAudit}
{vanwayplus}.
\newblock Independent reproduction and empirical audit of platonic {INTACT}.
\newblock \url{https://github.com/vanwayplus/open_solved_jepa}, 2026.
\newblock Software repository, accessed December 20, 2026.

\bibitem{clemente2026lajepa}
Mateo Cl{\'e}mente, George~Z. Xue, Amin Abyaneh, Liheng Ma, Rui~Heng Yang,
  Tongtong Cao, Zhanguang Zhang, and Yingxue Zhang.
\newblock {La-JEPA: Compact Robot Policies with Latent World Modeling}.
\newblock \href{https://arxiv.org/abs/2611.08156}{arXiv:2611.08156}, 2026.

\bibitem{meng2026jam}
Yanxu Meng, Yibin Yan, Ya~Zhang, and Weidi Xie.
\newblock {JAM: A Joint-Embedding Predictive Action Model for Visual Robot
  Control}.
\newblock \href{https://arxiv.org/abs/2612.10944}{arXiv:2612.10944}, 2026.

\bibitem{zhang2026policy}
Yang Zhang, Jiangyuan Zhao, Chenyou Fan, Jiayu Hu, Xiu Yuan, Chenjia Bai, and
  Xiu Li.
\newblock {V-JEPA Policy: Building Effective World-Action Models on Predictive
  Visual Latents}.
\newblock \href{https://arxiv.org/abs/2609.37250}{arXiv:2609.37250}, 2026.

\bibitem{fu2026lewam}
Minghao Fu, Tavis Siebert, Eryk Halicki, and Randall Balestriero.
\newblock {LeWAM: End-to-End World and Action Modeling with JEPAs}.
\newblock \href{https://arxiv.org/abs/2610.12818}{arXiv:2610.12818}, 2026.

\bibitem{mur2026vjepa21}
Lorenzo Mur-Labadia, Matthew Muckley, Amir Bar, Mido Assran, Koustuv Sinha,
  Mike Rabbat, Yann LeCun, Nicolas Ballas, and Adrien Bardes.
\newblock {V-JEPA 2.1: Unlocking Dense Features in Video Self-Supervised
  Learning}.
\newblock \href{https://arxiv.org/abs/2603.14482}{arXiv:2603.14482}, 2026.

\bibitem{qwen2024report}
{Qwen Team}.
\newblock {Qwen2.5 Technical Report}.
\newblock \href{https://arxiv.org/abs/2412.15115}{arXiv:2412.15115}, 2024.

\bibitem{hu2021lora}
Edward~J. Hu, Yelong Shen, Phillip Wallis, Zeyuan Allen-Zhu, Yuanzhi Li, Shean
  Wang, Lu~Wang, and Weizhu Chen.
\newblock {LoRA: Low-Rank Adaptation of Large Language Models}.
\newblock \href{https://arxiv.org/abs/2106.09685}{arXiv:2106.09685}, 2021.

\bibitem{lipman2022flow}
Yaron Lipman, Ricky T.~Q. Chen, Heli Ben-Hamu, Maximilian Nickel, and Matt Le.
\newblock {Flow Matching for Generative Modeling}.
\newblock \href{https://arxiv.org/abs/2210.02747}{arXiv:2210.02747}, 2022.

\bibitem{liu2023libero}
Bo~Liu, Yifeng Zhu, Chongkai Gao, Yihao Feng, Qiang Liu, Yuke Zhu, and Peter
  Stone.
\newblock {LIBERO: Benchmarking Knowledge Transfer for Lifelong Robot
  Learning}.
\newblock \href{https://arxiv.org/abs/2306.03310}{arXiv:2306.03310}, 2023.

\bibitem{jain2019attention}
Sarthak Jain and Byron~C. Wallace.
\newblock {Attention is not Explanation}.
\newblock \href{https://arxiv.org/abs/1902.10186}{arXiv:1902.10186}, 2019.

\bibitem{locatello2019assumptions}
Francesco Locatello, Stefan Bauer, Mario Lucic, Gunnar R{\"a}tsch, Sylvain
  Gelly, Bernhard Sch{\"o}lkopf, and Olivier Bachem.
\newblock Challenging common assumptions in the unsupervised learning of
  disentangled representations.
\newblock In {\em International Conference on Machine Learning}, pages
  4114--4124, 2019.

\bibitem{locatello2020weak}
Francesco Locatello, Ben Poole, Gunnar R{\"a}tsch, Bernhard Sch{\"o}lkopf,
  Olivier Bachem, and Michael Tschannen.
\newblock Weakly-supervised disentanglement without compromises.
\newblock In {\em International Conference on Machine Learning}, pages
  6348--6359, 2020.

\end{thebibliography}
